\documentclass[11pt,a4paper]{article}
\usepackage[utf8]{inputenc}
\usepackage[T1]{fontenc}
\usepackage{newtxtext,newtxmath}
\usepackage[textwidth=42pc,top=2.4cm,bottom=2.6cm]{geometry}
\usepackage{amsmath,array,graphicx,booktabs,rotating,url}
\usepackage[labelfont=bf,labelsep=period,font=small]{caption}
\usepackage{subcaption}
\usepackage[round,authoryear]{natbib}
\usepackage{authblk}
\usepackage{parskip}
\usepackage{microtype}
\usepackage[hidelinks]{hyperref}
\hypersetup{pdftitle={Dissociating word retrieval from semantic control in lesioned language models}, pdfauthor={He Wang, Jingbo Chen, Wei Yuan}}
\graphicspath{{./}}

\title{\Large\bfseries Dissociating word retrieval from semantic control in lesioned language models}
\author[1]{He Wang}
\author[1]{Jingbo Chen}
\author[1,*]{Wei Yuan}
\affil[1]{College of International Studies, National University of Defense Technology, Nanjing, China}
\affil[*]{Correspondence: Wei Yuan, \texttt{yuanwei@nudt.edu.cn}}
\date{}

\begin{document}
\maketitle

\begin{abstract}
\noindent Semantic dementia and stroke-induced semantic aphasia impair the same semantic tasks while showing opposite clinical markers: semantic dementia impairs rare words most, whereas semantic aphasia impairs choices against strong semantic distractors. Whether clinical markers separate lost conceptual knowledge from impaired access remains unresolved, because natural brain lesions span multiple functions and classical computational models test pre-specified modules or damage rules. Misreading a naming frequency effect or cue response can therefore misclassify inaccessible concepts as lost. We lesioned a pretrained mixture-of-experts language model (Qwen3-30B-A3B-Instruct-2507) with no built-in division of labor between storage, retrieval, and control, so we knew exactly what we damaged. Using only those two clinical contrasts on separate screening items, we localized two disjoint component sets. We evaluated sealed held-out items under frozen analysis rules against 200 matched random sets and a general-weakening baseline simulating an overall loss of model confidence. Disabling seven late-layer experts, which are small routed subnetworks, and one attention head, which passes information across words, selectively lowered the probability of rare target names from definitions without detectable loss in word-to-definition comprehension. This lesion also increased reliance on initial-letter cues, consistent with impaired word retrieval rather than degraded concepts. Conversely, disabling four middle-layer attention heads selectively impaired choices against strong distractors and, where the model generates its answer, raised misleading-cue cost, barely changing valid-cue benefit, consistent with impaired response selection. In an exploratory check on Phi-3.5-MoE, which failed our inclusion criterion on hard distractor items, six retrieval components that preserved ordinary text processing reproduced the naming-versus-comprehension profile whereas control heads did not reproduce the choice profile. Neither primary lesion reproduced the larger cue benefit, associative naming errors, or contextual-diversity effect of semantic aphasia, or the cross-task concept failure and poor cue recovery of semantic dementia. Among middle-layer lesions that impaired naming, only one optimized toward a shared conceptual store weakly induced cross-task failure, while cues still recovered naming. In this model, word retrieval and response selection emerge in separable components, a naming frequency effect and cue benefit arise without conceptual loss, and neither deficit produced cross-task failure with poor cue recovery.

\end{abstract}

\section{Introduction}

Patients with semantic dementia (SD), also termed the semantic variant of primary progressive aphasia, and patients with stroke-induced semantic aphasia (SA) fail the same everyday semantic tasks for different reasons \citep{jefferies2006semantic,corbett2009different,lambonralph2017neural}. Both groups err, for example, in naming pictures and choosing the word closest in meaning to a probe word \citep{jefferies2006semantic}. Across clinical tests, however, the two syndromes diverge (Figure 1, step 1). Patients with SD fail predominantly on rare words, such as zebra rather than horse, across naming and comprehension. They also name concepts worse than they comprehend them, fail the same concepts across tasks, and gain little help from the target's initial sounds \citep{lambonralph1998naming,lambonralph2001no,jefferies2006semantic,jefferies2008deficits,rogers2015disorders}. Patients with SA show minimal word-frequency sensitivity and perform worse on words used in many different contexts, termed high semantic diversity \citep{hoffman2011semantic,almaghyuli2012deficits}. They also fail to reject a strong semantic distractor, make associative naming errors such as nuts for a squirrel, suffer under misleading cues, and recover substantially when cued with the target's initial sounds \citep{jefferies2006semantic,jefferies2008deficits,soni2009l,noonan2010elucidating}. To explain this dissociation, the controlled semantic cognition (CSC) framework posits two systems. A shared conceptual store, or semantic hub, in the anterior temporal lobes degrades in SD. A frontotemporoparietal semantic control network shapes retrieval and selection from intact concepts and fails in SA \citep{jefferies2013neural,lambonralph2017neural}.

\begin{figure}[tbp]
\centering
\includegraphics[width=\textwidth]{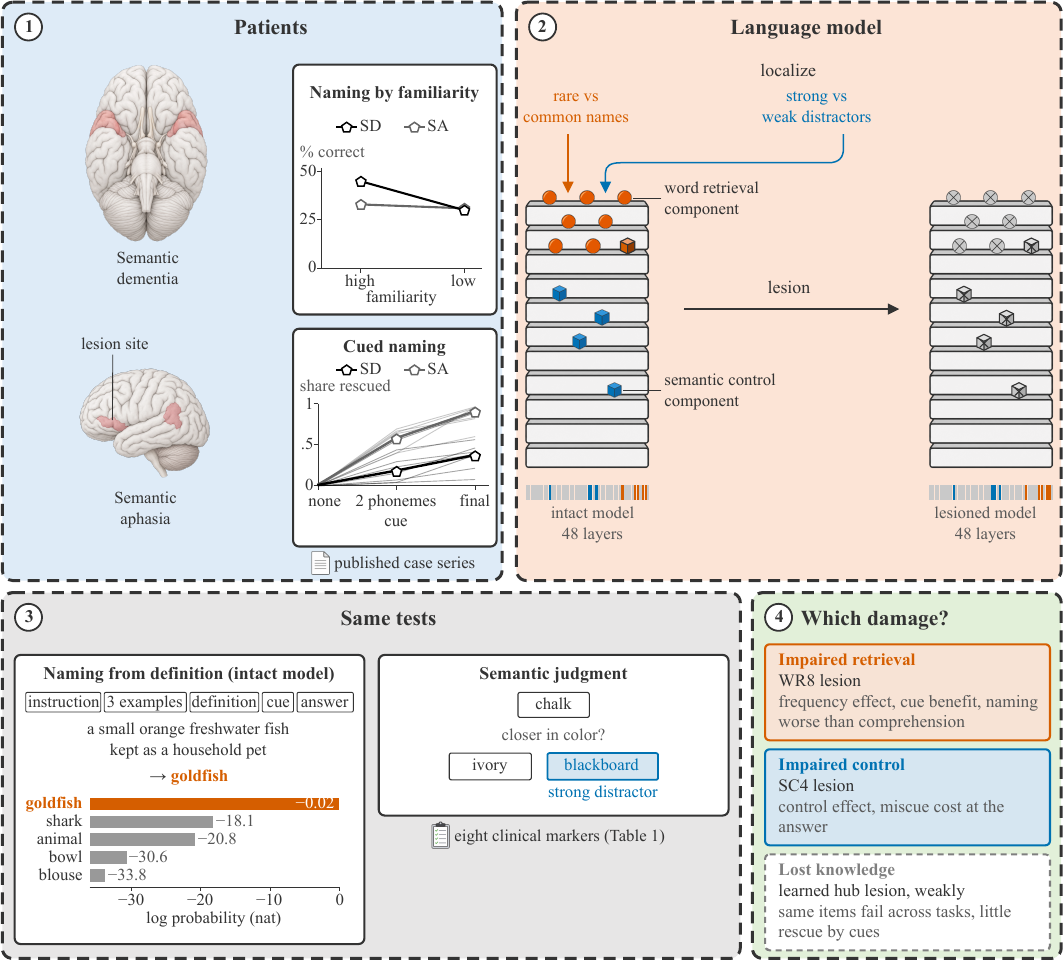}
\caption{\textbf{Study design.} (1) Patients with semantic dementia (SD) and semantic aphasia (SA) differ in their markers. The two panels replot published case series: picture naming of high- and low-familiarity items \citep{jefferies2006semantic} and the share of naming failures rescued by a phonemic cue, one line per patient \citep{jefferies2008deficits}. (2) We located components of the language model by the same contrasts, WR8 (orange) by rare against common names and SC4 (blue) by strong against weak distractors, and lesioned them. Spheres are experts and cubes attention heads. The strips show the 48 layers and the layers of each set. (3) Patients and the lesioned model take the same tests, shown with one real naming trial (its prompt and the intact model's log probability for each candidate) and one real judgment item. (4) The kind of damage each marker points to in the model: impaired retrieval (the WR8 lesion), impaired control (the SC4 lesion) and lost knowledge, which only a lesion optimized toward a damaged semantic hub approached, and weakly. The brain drawings and the layer stacks are schematic.}
\label{fig:design}
\end{figure}

Which internal deficit generates each marker matters for clinical assessment, because reading a naming frequency effect or cue response as proof of lost concepts can misclassify an access disorder. Neuropsychology distinguishes a storage deficit, in which knowledge is lost, from an access deficit, in which intact knowledge cannot be retrieved, and researchers still debate whether behavioral markers separate the two \citep{rapp1993distinction,warrington1996word,mirman2014we}. \citet{chapman2020evaluating} found that SD and stroke aphasia cohorts show comparable item consistency, failing the same items across tasks, and share executive deficits in general planning and attention. They concluded that patient profiles do not cleanly separate damaged representations from damaged access. Access can also fail at more than one stage. \citet{thompson2015varieties} distinguished failing to resolve competition between responses, in SA, from failing to activate concepts from sensory input, in Wernicke's aphasia. Speech-production studies separate conceptual loss from lexical retrieval deficits, in which intact concepts fail to activate their word forms. These deficits spare comprehension, while naming stays sensitive to word frequency and improves with cues \citep{dell1997lexical,foygel2000models,howard2006distinguishing,kittredge2008where,mirman2015neural,meteyard2018does}.

Three barriers prevent existing paradigms from settling which deficit drives each marker. First, natural lesions in patients span multiple anatomical zones and cannot be repeated or moved in one brain, graded, or restricted to single processing steps, so patient data alone cannot isolate which markers require lost concepts. Second, classical computational models showed that designed architectures reproduce these markers under damage. Damaging the hub, a central layer linking all input and output layers of a hub-and-spoke network, reproduced the graded deficit of SD \citep{rogers2004structure}. In a network that maps meaning onto sound, mild semantic damage impaired naming before comprehension \citep{lambonralph2001no}. Damaging a control mechanism coupled to learned representations reproduced SA. This lesion impaired comprehension most for words of high semantic diversity and the less common meanings of ambiguous words, and the model relied more on contextual cues \citep{hoffman2018concepts}. Yet each design fixed its parts or damage rules in advance: a designated hub \citep{rogers2004structure}, separate hub and control circuits \citep{hoffman2018concepts,jackson2021reverseengineering}, pre-specified weight-removal and fatigue rules \citep{gotts2002impact}, or one severity parameter in a hand-built lexical network \citep{roelofs2023accounting}. These designs leave open what components emerge when clinical markers themselves localize damage in an open-ended network trained on text. Third, recent studies that selectively disable parts of, or lesion, pretrained large language models (LLMs) align perturbed outputs with aphasia battery scores, syndrome subtypes, or picture-naming error distributions \citep{li2024toobig,wang2025emergent,wang2025bridging,roll2026artificial,wang2026componentlevel,yang2026lesioned,fridriksson2026stroke}. They do not contrast SD and SA markers on held-out items or intervene across prompt positions to test what localized components compute.

We address this problem by lesioning a pretrained mixture-of-experts (MoE) language model, a network in which we know exactly what we damaged. An MoE model routes tokens, which are words or subword pieces, across thousands of small feedforward expert subnetworks and attention heads, which pass information across token positions. It is pretrained and instruction-tuned solely to predict and generate text, with no component assigned to storage, retrieval, or control. Language models are a reasonable stand-in for the human language system, because their internal representations predict human brain activity during comprehension \citep{schrimpf2021neural,caucheteux2022brains,goldstein2022shared}. Moreover, functional localizers, the task contrasts that brain imaging uses to find language areas, isolate small sets of language-selective units in these models whose removal severely impairs language tasks \citep{alkhamissi2025llm}. We adapted clinical tests to text, asking the model, for example, to name goldfish from its definition or to judge whether chalk matches ivory or the strong distractor blackboard in color (Figure 1, step 3). A text-trained model uses written definitions and letter prefixes rather than pictures and spoken phonemes. Even so, known internal lesions provide a sufficiency test of diagnostic logic: they show which markers can arise while comprehension stays intact. Lesions localized by only the two defining contrasts, with pretrained weights fixed, allow us to answer three linked questions. First, does training induce disjoint component sets whose lesions doubly dissociate the rare-word naming marker from the distractor-control marker? Second, what does each set compute, and do those operations correspond to conceptual storage and semantic control or to post-conceptual word retrieval, which maps an intact concept onto its word form, and to response selection? Third, which markers of SD and SA arise from impaired retrieval or response selection, and which remain specific candidates for lost conceptual knowledge?

Answering these questions requires overcoming three methodological challenges (Figure 1, steps 2 to 4). First, a lesioned model can detect impaired control only if the intact model finds close distractors harder to reject while answering above chance. We screened candidate models on normed color and size judgments \citep{wu2022validated} and selected Qwen3-30B-A3B-Instruct-2507 \citep{yang2025qwen3} as our primary model, with Phi-3.5-MoE as an exploratory second model (Section~2.2). Second, selecting and testing on the same items risks circularity, and arbitrary damage can alter errors by adding prediction noise. We localized components on separate screening items by mean ablation, which replaces a component's output with its mean output on neutral text. We froze statistical decision rules before testing held-out items and compared targeted lesions against 200 matched random sets and a general-weakening baseline, which flattens the model's preferences among candidate answers and pulls them toward common words (Sections~2.4 and 2.5). Third, a double dissociation alone cannot identify what components compute or exclude a single severity continuum \citep{plaut1995double,dunn2003can}. We therefore tested identical concepts across production and comprehension formats, varied lesion strength and prompt position, and searched middle layers for lesions targeting a shared conceptual store (Sections~2.3 and 2.4).

Before examining the held-out items, we fixed four predictions (Section~2.5). H1 serves the first question, H2 the second, and H3 and H4 the third. Letters mark the separate tests of each prediction, such as H1a and H1b (Supplementary Table~S8). (H1) If the localizers found a division of labor rather than fitting their screening items, lesioning the set localized by the rare-word naming contrast should impair naming rare words from definitions on new items. Lesioning the set localized by the distractor contrast should likewise impair choices against strong distractors, and neither lesion should produce the other marker. (H2) If the first set retrieves words and the second selects among competing responses, the first lesion should impair naming and leave intact comprehension, tested as matching a word to its definition. The second lesion should instead impair choices among presented options and spare naming. If the first set held concepts, its lesion should impair comprehension too. (H3) If the two lesions damage different operations rather than weakening the model, they should shift naming errors differently, and the control lesion should shift them toward associates, as in SA, by more than the general-weakening baseline predicts. (H4) Our cue and miscue gave the first two letters of the name or of an associate. If cue dependence, the cue benefit plus the miscue cost, marks impaired control as in SA, naming should depend more on cues after the control lesion than after the retrieval lesion. Resisting the associate that a miscue favors requires selecting among competing responses, whereas a correct cue favors the target. A control lesion applied where the model produces its answer should therefore raise miscue cost more than it changes cue benefit.

Our held-out evaluations make three contributions:

\begin{enumerate}
\item \textbf{Emergent double dissociation in a language model with no built-in division of labor (Section~3.1).} Clinical localizers isolated disjoint sets in Qwen3-30B-A3B-Instruct-2507: seven late-layer experts plus one attention head (word retrieval components, WR8) and four middle-layer attention heads (semantic control components, SC4). Lesioning WR8 selectively impaired rare-word naming and lesioning SC4 selectively impaired high-demand distractor rejection, with larger selective deficits than all 200 matched random sets on both contrasts. In exploratory checks on Phi-3.5-MoE, which failed the inclusion criterion, six retrieval components that preserved ordinary text processing reproduced the naming-versus-comprehension profile whereas control heads did not reproduce the choice profile.
\item \textbf{Mechanistic separation of output-stage word retrieval from response selection (Section~3.2).} Comparisons across formats, lesion strengths, and prompt positions showed that WR8 supplies direct evidence for the target's first token where the model generates its answer. Its lesion caused no detectable loss in word-to-definition matching. Conversely, SC4 resolves competition among presented options, and partial lesions of the two sets trace diverging trajectories across naming and choice loss. The naming-frequency localizer thus isolated post-conceptual word retrieval rather than conceptual storage.
\item \textbf{Tests of each clinical marker under retrieval lesions, selection lesions, and searches for a conceptual store (Sections~3.3 to 4.2).} These tests showed that rare-word naming deficits and cue benefits arise without conceptual loss, whereas answer-stage miscue cost above cue benefit tracks impaired response selection. Neither lesion reproduced the associative errors, cue-benefit advantage, or semantic-diversity effect of SA. Cross-task failure paired with poor cue recovery resisted both lesions. A lesion optimized toward a shared conceptual store approximated only the cross-task failure, and only weakly. That pair therefore remains the CSC candidate for lost conceptual knowledge.
\end{enumerate}

\section{Materials and methods}

\subsection{Study overview}

Our pipeline links clinical neuropsychology to causal interventions in a fixed pretrained language model in four stages (Figure 1). First, we adopt two defining clinical contrasts of SD and SA: rare-versus-common naming difficulty and high-versus-low semantic distractor interference (Figure 1, step 1). Second, we verify that the intact model registers human-like distractor interference above chance. We then apply those contrasts on separate screening items to localize disjoint sets of word retrieval components (WR8) and semantic control components (SC4) among the model's routed experts and attention heads (Figure 1, step 2). Third, keeping pretrained weights fixed, we test the intact and lesioned model on held-out items across four clinical task paradigms while varying lesion strength and prompt position. Examples are naming goldfish from its definition and matching chalk with ivory against its associate blackboard (Figure 1, step 3). Fourth, we compare lesion profiles across the eight clinical markers in Figure 1 against matched random component sets, a two-parameter general-weakening baseline, and optimization-searched middle-layer lesions targeting a shared conceptual store (Figure 1, step 4). Each item set includes held-out test items kept sealed from lesion analyses until its decision rules were frozen in Git, while sets used to select or fit lesions also include separate screening and development splits (Supplementary Table~S3).

\subsection{Candidate models, mixture-of-experts architecture, and inclusion criterion}

Our primary model, Qwen3-30B-A3B-Instruct-2507 \citep{yang2025qwen3}, is a pretrained MoE transformer trained further to follow instructions. It splits input text into sequential token positions. A common word such as fish is one token, and rarer words span multiple subword tokens. The model processes them through 48 stacked layers that read from and add to a shared state vector at each position (Figure 1, step 2). Each layer runs 32 attention heads gathering information from earlier positions, followed by an MoE block of 128 small feedforward expert subnetworks, of which a learned router activates eight per token. Across 48 layers, these 6,144 experts and 1,536 heads form 7,680 individually lesionable components. We loaded the model at a pinned revision with fixed weights (Supplementary Material S1 details revisions, float16 forward computation with float32 output scoring, software, and hardware).

Because a lesioned model can test impaired control only if the intact model registers semantic interference above chance, we evaluated candidate models on all 480 normed two-choice judgments of \citet{wu2022validated}. Each feature-matching item pairs a probe word with a target and a distractor, such as chalk with ivory versus blackboard, and asks which matches the probe in color or size (Figure 1, step 3). People err more when the distractor is closer in meaning to the probe than the target is. Target over distractor strength (TDS) quantifies this as probe-to-target minus probe-to-distractor similarity, so lower values mark stronger interference. Splitting the 160 feature-matching items at the within-task TDS median defines 80 high-demand and 80 low-demand items. To cancel option-position bias \citep{pezeshkpour2024large,zheng2024large}, every two-choice item appeared in both orders, A then B and B then A. At the final prompt position predicting the answer letter, the model assigns each token an unnormalized score, termed a logit, where a 0.69-logit difference doubles choice odds. An item's \textbf{margin} is the correct minus incorrect label logit averaged across both orders, and positive margins count as correct. For model screening, we regressed margins across the 160 feature-matching items on TDS with task as a covariate and defined the \textbf{baseline control effect} ($E = 0.615\,\beta_{\mathrm{TDS}}$) as the predicted margin drop across the TDS range.

Fixed before the Qwen search, our inclusion criterion required high-demand accuracy above chance, with a lower 95\% bootstrap confidence limit above .50 across concept groups (Section~2.5). It also required a baseline control effect with a lower 95\% limit above 0.20 logits. Supplementary Material S1 documents an earlier stricter form and the model census. We tested 12 of 13 candidate models on the criterion and checked one for format only. Of the tested models, 10 failed high-demand accuracy despite positive control effects, and two Qwen3-30B-A3B releases passed (Supplementary Table~S1). Qwen3-30B-A3B-Instruct-2507 passed both criteria and answered synonym and spelling items well above chance. To check generality, we also ran an exploratory search and battery in Phi-3.5-MoE, which showed a baseline control effect of 1.57~[1.13,~2.02]~logits (95\% bootstrap interval in brackets) while scoring .39~[.29,~.49] on high-demand items, below chance (Supplementary Material S1.1).

\subsection{Evaluation materials and behavioral readouts}

We evaluated four item sets modeled on clinical patient tests (Figure 1, step 3). For new sets, the first author designed the items and rules, definitions were drafted from WordNet dictionary definitions, termed glosses \citep{miller1995wordnet}, with language-model assistance, and the second author reviewed the final items (Supplementary Material S2 gives counts, seeds, intact validity filters, and prompts).

\subsubsection{Semantic control judgments}

To measure distractor rejection, the first set used all 480 two-choice items from \citet{wu2022validated}. These comprise 160 color and size feature-matching items such as chalk with ivory versus blackboard, 160 synonym items judging whether words such as embryo and fetus are similar in meaning, and 160 non-semantic string-matching items judging spelling similarity. Synonym-item word frequencies came from the SUBTLEX-UK norms of \citet{vanheuven2014subtlexuk}. Because string matching needs no conceptual knowledge, impairing it as much as feature matching indicates non-semantic damage. Partitioning by shared probe words into screening, development, and held-out test splits left 63 string-matching and 129 semantic test items (63 feature-matching and 66 synonym items). On those 63 feature-matching test items, split at the within-task TDS median, a lesion's \textbf{control effect} was its extra margin loss on high- minus low-demand items.

\subsubsection{Naming from definition}

Adapting picture naming for a text-only model, we tested naming from definition across 600 concrete single-word nouns (240 screening, 120 development, and 240 held-out test concepts) sampled across six bins of the SUBTLEX-US Zipf log frequency scale \citep{brysbaert2009moving}. Component selection used the initial batch of 120 screening concepts before the pool was expanded to 600 without repeating selection. Each definition was a WordNet noun gloss excluding the target's root, requiring retrieval rather than copying. Targets were split into rare and common words at the fixed initial-batch Zipf median of 3.00, and the \textbf{frequency effect} measured extra target log-probability loss (Section~2.3.5) on rare minus common targets.

\subsubsection{Multi-format naming, error, and cueing battery}

To compare naming errors, cueing, selection, comprehension, and copying on identical concepts, we built a \textbf{naming battery} of 160 held-out test concepts and two 40-concept calibration sets. These served to fit baseline parameters and explore mechanisms without re-selecting components. Each prompt opened with three worked demonstrations. Each concept paired its definition and name with four error foils: a coordinate and superordinate from WordNet, an associate from Small World of Words norms \citep{dedeyne2019small}, and a frequency- and length-matched unrelated noun. For goldfish (``a small orange freshwater fish kept as a household pet''), the foils were shark, animal, bowl, and blouse.

Each concept appeared in four formats. First, free naming from definition showed no options. It was tested unhinted, with an \textbf{initial-letter cue} (``Hint: the word starts with go''), which is a written analogue of a two-phoneme cue, or with an \textbf{initial-letter miscue} giving the associate's first two letters (``Hint: the word starts with bo''). The hint appeared in the prompt, so the model generated the full word. Second, six-option choice presented the five candidates plus ``cannot tell'' across six cyclic letter rotations. Third, \textbf{word-to-definition matching} tested comprehension. It gave goldfish and asked for its definition over a close foil in both orders, with 156 same-category and 4 same-domain foils. Fourth, \textbf{word copying} asked the model to repeat the given word. Before lesion runs, intact-model validity filters retained concepts where the intact model favored the target. They left 156 test concepts for error types and 100 for primary cueing. A broader prefix rule left 132 for progressive cueing, which gave prefixes from one letter up to all letters except the last (Supplementary Material S2.3).

\subsubsection{Multi-task semantic families}

To test cross-task item consistency and semantic diversity, we built 120 held-out \textbf{final families}, 40 per frequency band, from WordNet 3.0 word meanings (senses) paired with British National Corpus log frequency and word-level semantic diversity norms from \citet{hoffman2013semantic}. They combine 63 original and 57 extension test families, alongside 121 screening and development families. Each family tested one concept on naming from definition, synonym choice, \textbf{definition choice}, and word copying. Definition choice tested comprehension by asking for the target's definition over a close same-category foil in both orders. Because family naming prompts did not specify lowercase output, an exploratory rescore summed lowercase and capitalized target probabilities across family analyses (Supplementary Material S3.12).

\subsubsection{Response readouts and formal scoring metrics}

Because lesions can weaken target preference before changing the top-ranked word, whereas clinicians score overt speech, we recorded two \textbf{readouts}. First, \textbf{candidate scores} measure continuous support for specified answers. For naming, given prompt $x$ and candidate word $w = (w_1, \dots, w_T)$ of $T$ tokens, we summed its token log-probabilities:

\begin{equation}
\ell(w)=\sum_{t=1}^{T}\log P(w_t \mid x, w_{<t})\label{eq:1}
\end{equation}

where $P(w_t \mid x, w_{<t})$ is the conditional probability of $w_t$ given $x$ and preceding tokens $w_{<t}$, in natural log units (\textbf{nats}). The 240-concept naming task also scored the end-of-turn token, whereas the battery and families scored word tokens only. To smooth slight batch-composition sensitivity in MoE routing and floating-point reductions, scores were averaged across three fixed batch sizes per task unless noted (Supplementary Material S1 and S2). Two-choice items used the logit margin of Section~2.2, and six-option choice used, within each rotation, the log-odds of the correct label against the other five labels' combined probability, averaged across rotations. A lesion's \textbf{loss} is intact minus lesioned score. A loss of 0.69 nats halves word probability, and 0.69 logits halves choice odds. Nats and logits are never compared directly. WR8's \textbf{direct contribution} measured lexical evidence supplied at naming onset, following \citet{geva2022transformer}. It projected the activation removed from WR8 at the final prompt position ($h - \mu$) through the final output projection onto the target's first token, minus the mean across the other concepts' first tokens. This readout is descriptive, without a random-set baseline.

For error profiles, $\exp \ell(w)$ was normalized across the five candidates to sum to one. For cueing, restricted target-over-associate log-odds $q = \ell(\mathrm{target}) - \ell(\mathrm{associate})$ in nats defined \textbf{cue benefit} $b = q_{\mathrm{cue}} - q_{\mathrm{none}}$, \textbf{miscue cost} $m = q_{\mathrm{none}} - q_{\mathrm{miscue}}$, and \textbf{cue dependence} $R = b + m = q_{\mathrm{cue}} - q_{\mathrm{miscue}}$. While $R$ is independent of $q_{\mathrm{none}}$, $b$ and $m$ in mechanism tests (H2e, H4d, H4e) used a $q_{\mathrm{none}}$ baseline with correctly hinted demonstrations and an unhinted test item so demonstration format stayed constant across cue conditions (Supplementary Material S2.7). Second, \textbf{generated answers} used deterministic greedy generation, with non-synonym errors classified by a language model blind to lesion and cue labels (Supplementary Material S2.3 and S2.5). In progressive cueing, an uncued failure counted as \textbf{rescued} when a cued trial succeeded. Lesion states that lowered word copying by over five percentage points were excluded.

\subsection{Component localization and causal lesion interventions}

Following neuroimaging functional localizers \citep{alkhamissi2025llm}, screening searches in Qwen3-30B-A3B-Instruct-2507 selected components solely by the two clinical contrasts. Attribution patching \citep{syed2024attribution} used single-pass gradients to rank all 7,680 components, and the top 32 candidates per contrast were verified one by one with mean ablation (Figure 1, step 2). Each candidate went to its larger standardized direction, with ties to control. On control screening items, ranking by raw control effect and dropping domain-general candidates whose string-matching loss exceeded their control effect isolated four attention heads in layers 9, 24, 25, and 27 (\textbf{SC4}). On naming screening items, we ranked candidates by rare-minus-common naming loss, with token count as a covariate and no string filter. After one prespecified development expansion from four to eight candidates, this ranking isolated seven routed experts and one head in layers 37 to 46 (\textbf{WR8}), disjoint from SC4. \textbf{WR30} extends this ranking to 30 components (16 experts and 14 heads, Supplementary Table~S2).

To remove task signals without feeding atypical zero vectors to later layers, \textbf{mean ablation} replaced a component's output vector, or activation, $h$ with its mean $\mu$ over 200 neutral WikiText-103 passages \citep{merity2017pointer,li2024optimal,zhang2024towards}:

\begin{equation}
h'=\mu+\alpha\,(h-\mu)\label{eq:2}
\end{equation}

where $h'$ is the lesioned activation and retention factor $\alpha$ scales deviations from $\mu$: $\alpha = 1$ is intact, \textbf{complete ablation} ($\alpha = 0$) removes task-specific output, \textbf{graded ablation} ($\alpha \in \{0.75, 0.50, 0.25\}$) models partial loss \citep{guest2020simulating}, and \textbf{amplification} ($\alpha = 2$) doubles deviations. Expert ablation alters only tokens routed to that expert and leaves the router intact. Because no strength of SC4 impaired development naming as much as WR8 did, main comparisons used $\alpha = 0$ for both sets. \textbf{Position-restricted lesions} applied Equation (2) only within selected spans and left other positions intact (Supplementary Material S3.3). The spans included the middle cue span and the \textbf{answer positions}, which are the final prompt token plus the answer's tokens. A \textbf{joint lesion} ablated WR8 and SC4 together, with interaction defined as joint loss minus the sum of single losses, where zero means additivity.

To test whether internal damage produces SD's lost-knowledge profile, we evaluated three further lesion classes on the 120 final families, following \citet{hoffman2018concepts}. For \textbf{learned lesions}, an optimizer fitted a gate, one $\alpha$ value per component, across all 2,048 experts and 512 heads in layers 16 to 31 on the 121 non-test families. From three seeds, development items selected soft states, which applied the learned gates, and hard sets, which fully mean-ablated the components whose gates closed most. The optimizer targeted three objectives: a semantic-hub profile of shared rare-word losses in naming and definition choice as in \citet{rogers2004structure}, comprehension loss alone with WR30 members excluded, or joint target-and-synonym loss against a coordinate. \textbf{Broad lesions} scaled all experts in layers 16 to 31 to retain 90\% to 10\% of output. \textbf{Weight-masking lesions} \citep{roll2026artificial} zeroed random fractions of single-layer weight matrices, and nine development-selected masks were carried to the final families alongside intact, single, joint, broad, and learned states (32 states, Supplementary Material S3.5 to S3.7). Cross-task \textbf{item consistency} was the partial correlation between naming and definition-choice losses across the 120 final families, controlling for frequency, token count, semantic diversity, and intact scores.

\subsection{Specificity controls, clinical alignment, and statistical analysis}

We compared WR8 and SC4 each against 200 \textbf{matched random component sets} preserving count, type, exact layers, and, for experts, within-layer routing-frequency percentile within 25 percentage points, without matching activation norm or neutral-text loss \citep{alkhamissi2025llm}. Random sets were not run for learned, broad, or weight-masked family lesions. Raising neutral-text loss on 40 WikiText-103 passages by over 10\% marked general language damage. For position-restricted states, whole-sequence ablation served as the proxy. To rule out generic flattening of confidence toward common words on error and cueing tests, a \textbf{general-weakening baseline} predicted candidate probabilities $\hat{\boldsymbol p}$ from intact log-probabilities $\boldsymbol\ell$:

\begin{equation}
\hat{\boldsymbol p}=(1-\lambda)\,\mathrm{softmax}(\boldsymbol\ell/\tau)+\lambda\,\boldsymbol\pi\label{eq:3}
\end{equation}

where $\mathrm{softmax}$ normalizes scores, temperature $\tau \ge 1$ flattens candidate differences, and $\lambda \in [0,~1]$ mixes in a corpus-frequency prior $\boldsymbol\pi$. Fitted per lesion and task on 40 calibration concepts, $\tau$ and $\lambda$ predicted unhinted, cued, and miscued distributions. The \textbf{excess} is the observed minus the predicted effect.

Published SD and SA benchmarks came from \citet{jefferies2006semantic}, \citet{jefferies2008deficits}, \citet{soni2009l}, and Hoffman, Rogers, et al. (2011) (Supplementary Material S4), with no new human data collected. Whereas patient progressive cues lengthened within a trial, the model received each letter prefix as a separate trial. Uncertainty was estimated by 95\% percentile intervals from 10,000 paired bootstrap resamples of concept groups, concepts, or families. One-sided bootstrap \emph{p} values were Holm-corrected within the frozen test families \citep{holm1979simple}, with the maximum \emph{p} taken across conjunctive conditions. H1a and H1b were separate interval-rule confirmations. The primary battery family held H3a and H4a, and the secondary family held H2a to H2c, H3b, H4b, and H4d (historical S1 to S6). The graded/positional family held H2d to H2g, H4c, and H4e (historical R1 to R6, Supplementary Tables~S4 and S8). Three qualifications apply to our internal Git freezes (Supplementary Material S5). First, no public preregistration was filed. Second, intact scores were inspected for G1 model choice and M3 validity filtering before lesion runs. Third, at the graded/positional freeze, the intact, WR8, SC4, and SC4 answer-position battery results were already known, and H4e's answer arm repeats H4d. Smallest effect sizes of interest were 0.20 nats or logits (.05 for error probabilities). Joint naming additivity was tested within $\pm 0.20$ nats. Following \citet{lakens2017equivalence}, spared comprehension was tested against a 0.73-logit noninferiority margin, one fifth of the calibration intact standard deviation. In Section~3, frozen-rule tests are labeled \textbf{confirmatory}, prespecified threshold-free readouts \textbf{descriptive}, and follow-up analyses \textbf{exploratory}.

\section{Results}

\subsection{Emergent double dissociation between the frequency and control markers}

Our first question concerned a language model with no built-in division of labor, trained solely on text prediction and instruction following. We asked whether such a model develops disjoint component sets whose lesions selectively reproduce the rare-word naming marker of SD and the distractor-control marker of SA on held-out items. In patient cohorts, rare words severely impair naming and comprehension in SD while leaving SA comparatively unaffected, whereas strong semantic distractors impair choices in SA while leaving SD largely unaffected \citep{lambonralph1998naming,jefferies2006semantic,hoffman2011semantic,almaghyuli2012deficits}. If the screening localizers of Section~2.4 captured generalizable functional specialization rather than noise on the screening items, disabling SC4 on held-out items should selectively enlarge distractor-driven choice errors without inducing a rare-word naming deficit. Conversely, disabling WR8 should selectively impair rare-word naming without enlarging distractor interference (Figure 2A).

\begin{figure}[tbp]
\centering
\includegraphics[width=\textwidth]{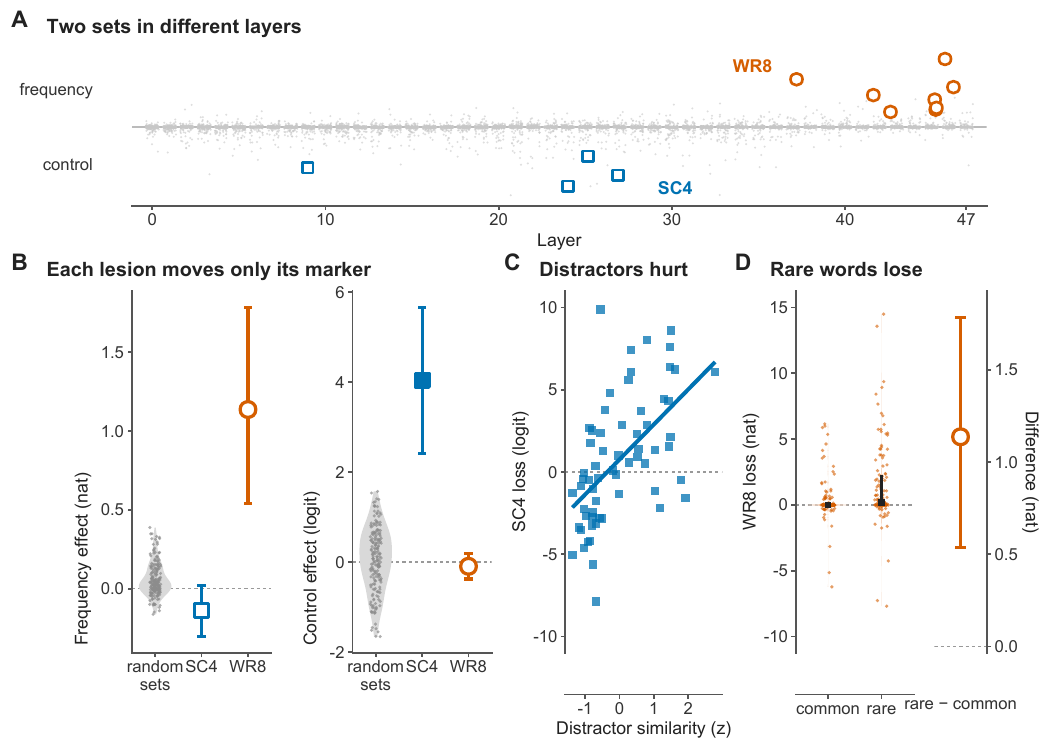}
\caption{\textbf{Two component sets that dissociate the frequency and control markers.} (A) Attribution-patching scores of all 7,680 components by layer, frequency above, control below, and the WR8 and SC4 members. (B) Frequency effect over 240 held-out concepts and control effect over 63 held-out items after each lesion and after 200 matched random sets, with the SC4 control effect as confirmatory test (H1a) and the lesions contrasted on each marker (H1b). (C) SC4 loss per item against distractor similarity, 63 items. (D) WR8 naming loss of 120 common and 120 rare concepts, with median and quartiles, and their difference. Error bars are 95\% bootstrap intervals over concepts or concept groups. In all figures, color and shape identify the lesion or patient group, filled symbols mark confirmatory tests, and open symbols mark descriptive or exploratory measures.}
\label{fig:dissociation}
\end{figure}

Before examining lesions, we applied the development-stage inclusion check (Section~2.2) to the intact Qwen3-30B-A3B-Instruct-2507 model, using the normed judgments of \citet{wu2022validated}. Across the feature-matching items, the intact model answered .63~[.52,~.73] of the 80 high-demand items correctly, above the .50 chance level that the inclusion criterion requires. It also exhibited a baseline control effect of 5.54~[3.79,~7.21]~logits across the TDS range (Supplementary Table~S1). Because close semantic distractors such as blackboard for chalk already taxed the intact model without driving it to chance, subsequent lesions could be tested for selective amplification of semantic interference.

Disabling the four middle-layer attention heads in SC4 selectively amplified this interference on held-out items (confirmatory test H1a, Figure 2B). Across the 63 held-out feature-matching items, complete ablation of SC4 lowered the choice margin by 4.05~[2.41,~5.66]~logits more on high-demand items than on low-demand items. Item-by-item regression showed that SC4 lesion loss scaled steeply with how closely the distractor resembled the probe in meaning (Figure 2C). The loss rose by 2.13~[1.28,~2.91]~logits per standard deviation of probe-to-distractor similarity in the norms of \citet{wu2022validated}. None of 200 matched random sets of four attention heads from the same layers reached this control effect, which had a random-set median of 0.09 logits and a maximum of 1.57 logits (Figure 2B). On the 63 held-out non-semantic string-matching items, SC4 caused a descriptive loss of 0.85~[0.56,~1.14]~logits, one fifth of its semantic control effect, indicating that SC4 does not act solely on the two-choice answer format.

Conversely, disabling the seven late-layer experts and one attention head in WR8 selectively impaired naming rare concepts from their definitions, paralleling the naming frequency gradient of SD (Figure 2D). Across the 240 held-out naming concepts, complete ablation of WR8 lowered target-name log-probability by 1.14~[0.54,~1.78]~nats more for rare targets than for common targets (descriptive single-lesion readout). None of 200 layer-, type-, and routing-matched random sets reached WR8's effect. Scored in the single batch layout used for the random sets, that effect was 1.12 nats, versus a random-set median of 0.04 nats and maximum of 0.39 nats (Figure 2B, Supplementary Material S3.1). Because subword tokenization splits rare English nouns into more tokens than common nouns (averaging 2.4 versus 1.7 tokens) and Equation (1) sums log-probabilities across tokens, exploratory regressions checked whether token length or baseline item difficulty explained this frequency effect. Holding token count constant narrowed the summed rare-versus-common difference to 0.65~[$-$0.03,~1.33]~nats, with each extra token adding 0.74~[0.25,~1.23]~nats of loss. Even so, two length-invariant exploratory measures showed that the rare-word penalty did not reduce to token count: WR8 lowered per-token log-probability by 0.42~[0.16,~0.69]~nats more on rare targets than on common targets, and pushed the vocabulary rank of the target's first token down further on rare targets by 0.24~[0.06,~0.44] on a log scale. Adjusting for the intact model's baseline log-probability of each target name left the WR8 frequency effect at 1.15~[0.50,~1.84]~nats, and at 0.68~[$-$0.02,~1.36]~nats when also adjusting for token count. In overt greedy generation on the same 240 concepts, accuracy dropped from .51 to .39 on rare names and from .80 to .73 on common names, giving no reliable overt frequency difference at .04~[$-$.04,~.13] (exploratory).

Comparing both lesions across both held-out benchmarks established a crossover double dissociation (confirmatory conjunctive test H1b, Figure 2B). On the 240 held-out naming concepts, ablating SC4 left overall naming unchanged (loss of 0.03~[$-$0.05,~0.12]~nats) and produced no rare-word penalty ($-$0.14~[$-$0.30,~0.02]~nats), matching the absent frequency effect of SA. On the held-out semantic control benchmark, ablating WR8 left overall performance across all 129 feature-matching and synonym items unchanged ($-$0.03~[$-$0.24,~0.20]~logits) and produced no control effect on the 63 feature-matching items ($-$0.09~[$-$0.37,~0.20]~logits). On the 63 string-matching items, the same lesion raised margins by 0.69~[0.55,~0.83]~logits (descriptive). Directly contrasting the two lesions, WR8 produced a naming frequency effect 1.28~[0.65,~1.94]~nats larger than SC4 did, while SC4 produced a control effect 4.14~[2.43,~5.80]~logits larger than WR8 did. Both lower confidence limits cleared our prespecified 0.20 threshold for substantive effects. Neither lesion caused general language breakdown: next-token prediction loss on the 40 neutral passages rose by 1.3\% under WR8, 1.4\% under SC4, and 2.9\% under the joint lesion in the battery run (and 1.3\%, 1.8\%, and 3.4\% in the family run), all well below the 10\% limit. Structurally within the network, SC4 consists of middle-layer attention heads (layers 9 to 27), whereas WR8 consists of seven routed experts and one attention head in late layers (layers 37 to 46, Figure 2A).

Exploratory checks were consistent with multiple component sets per marker and partial recurrence in a second architecture. Setting component outputs to zero (zero ablation) on development items reproduced both between-lesion contrasts, at 0.76~[0.10,~1.48]~nats for rare-word naming and 8.28~[5.49,~11.15]~logits for semantic control. Repeating selection in Qwen3-30B-A3B-Instruct-2507 isolated a disjoint eight-component retrieval set (WR8b) that produced a held-out frequency effect of 1.06~[0.36,~1.77]~nats (0 of 200 matched random sets reached it). We also identified an alternative four-component control set sharing one head with SC4 (SC4b, control effect 3.22~[2.12,~4.34]~logits) and a 32-component learned control set sharing zero members with SC4 (SC32, Supplementary Material S3). The exploratory second model, Phi-3.5-MoE, failed the high-demand accuracy requirement of the inclusion criterion and therefore cannot validly test semantic control under our rule (Supplementary Material S1.1). Its control search selected four early-layer heads (layers 0 to 6) with a held-out control contrast of 6.22~[4.78,~7.62]~logits (more than all 200 random sets, maximum 1.85 logits) and no rare-word naming shift ($-$0.63~[$-$2.47,~1.28]~nats). Phi's retrieval search selected eight components. Two of them were experts active at the opening token of every passage, and their removal broke ordinary text processing (ablating all eight raised neutral-text loss by 163\%). Removing those two left six components that impaired rare-word naming by 0.78~[0.35,~1.23]~nats (more than all 100 matched random sets run for Phi, maximum 0.29 nats, with neutral-text loss up 2.0\%). Because a behavioral double dissociation in a distributed network can still arise without separate modules or along a single severity continuum \citep{plaut1995double,dunn2003can}, and does not distinguish degraded concepts from impaired word retrieval, we next probed what WR8 and SC4 compute.

\subsection{Word retrieval versus selection among competing responses}

Our second question was what computational operations WR8 and SC4 perform on the same concepts. In SD, object naming falls further than word comprehension on identical items \citep{lambonralph2001no}. That gap could reflect partially degraded conceptual representations that suffice for recognition while failing production, or intact conceptual representations paired with impaired post-conceptual word retrieval. Conversely, patients with SA struggle when competing response candidates must be resolved \citep{jefferies2006semantic,thompson2015varieties}. These two accounts yield contrasting predictions across task formats and token positions on the 160 held-out concepts of our naming battery (Section~2.3.3). If WR8 retrieves the target word's form rather than storing the concept itself, disabling WR8 should impair free naming from definition while sparing word-to-definition comprehension matching on the exact same concepts. The lesion's causal impact should also concentrate at the answer positions where the word is produced rather than at the earlier positions where the definition is read. Conversely, if SC4 resolves competition among explicit alternatives, disabling SC4 should impair six-option choice while sparing free naming, where no competing option words appear in the prompt.

Testing the 160 held-out battery concepts across formats supported both predictions (Figure 3A). In free naming versus six-option choice, WR8 and SC4 produced opposite deficits (confirmatory conjunctive test H2a, Holm-corrected \emph{p}~$<$~.001). Ablating WR8 lowered target-name log-probability by 0.81~[0.41,~1.24]~nats more than ablating SC4 did (0.84~[0.45,~1.26]~nats under WR8 versus 0.03~[$-$0.02,~0.08]~nats under SC4). In six-option choice on the same concepts, ablating SC4 lowered the correct label's log-odds margin by 1.64~[1.53,~1.75]~logits, whereas ablating WR8 raised that margin by 0.86 logits (a loss of $-$0.86 logits), a between-lesion difference of 2.50~[2.39,~2.62]~logits. Critically, WR8 spared word-to-definition comprehension within its prespecified bound (confirmatory test H2b, Holm \emph{p}~$<$~.001, Figure 3A). While WR8 lowered free naming of concepts such as goldfish by 0.84~[0.45,~1.26]~nats, its loss on matching the word goldfish to its definition against a close foil was $-$0.01~[$-$0.10,~0.09]~logits. This loss lay well inside both the prespecified 0.73-logit noninferiority margin and 0.20 logits. In the exploratory Phi-3.5-MoE battery check, the six viable retrieval components similarly impaired naming while sparing word-to-definition matching, whereas Phi's control heads slightly improved six-option choice instead of impairing it (Supplementary Material S1.1).

\begin{figure}[tbp]
\centering
\includegraphics[width=\textwidth]{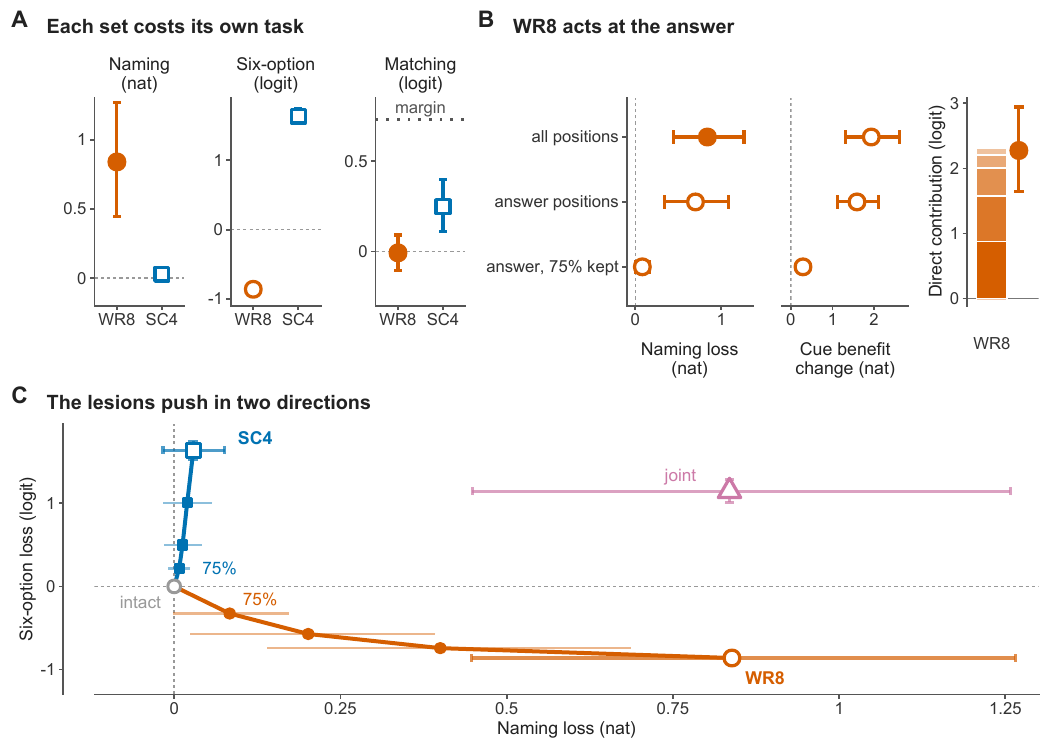}
\caption{\textbf{Word retrieval and selection among competing responses.} (A) Loss in naming, six-option choice and word-to-definition matching, WR8 costing naming and SC4 the choice (H2a), the noninferiority margin dotted (H2b). (B) Naming loss and change in cue benefit (100 concepts at all positions, 132 otherwise) for WR8 lesioned at all positions, at the answer positions, and there with 75\% of its output kept (H2e), and the direct contribution of its eight members to the name, one bar segment per member, with the set's estimate beside it (H2c). (C) Naming against six-option loss as each lesion is graded from 75 to 0\% kept (H2d), and the joint lesion (H2g). A difference in degree would put the two trajectories on one line, and they diverge. Error bars are 95\% bootstrap intervals over 160 concepts unless stated.}
\label{fig:retrieval}
\end{figure}

Because WR8 also elevated margins on multiple-choice tasks, we used position-restricted lesions and direct contribution measurements to test directly where and how WR8 acts during naming (Figure 3B). Restricting the WR8 ablation solely to the answer positions, after the model had processed the entire definition intact, reproduced most of the full-sequence naming deficit (0.70~[0.34,~1.09]~nats versus 0.84 nats across all positions, exploratory, Supplementary Material S3.3) while leaving word copying unchanged. Projecting the activation vector removed from WR8 at the final prompt position through the model's final output projection showed a positive direct contribution: WR8 added 2.28~[1.65,~2.94]~logits more to the first token of the target name than, on average, to the first tokens of the other concepts' names (confirmatory test H2c, Holm \emph{p}~$<$~.001, Figure 3B). Furthermore, we varied WR8 locally at the answer positions while keeping earlier reading positions intact. Retaining 75\% of its output there instead of 0\% recovered 0.62~[0.31,~0.95]~nats of naming log-probability and simultaneously reduced the benefit gained from an initial-letter cue (``go'' for goldfish) by 1.45~[0.96,~2.02]~nats (confirmatory conjunctive test H2e, Holm \emph{p}~$<$~.001, Figure 3B). Restoring WR8 output at the answer positions directly reduced reliance on the two-letter cue, indicating that the cue compensates for part of the first-token lexical evidence WR8 supplies there.

To test whether WR8 and SC4 differ qualitatively in kind rather than lying at two points along a single severity continuum, we varied retained output $\alpha$ across 75\%, 50\%, 25\%, and 0\% (Equation 2). Note that intact, full WR8, and full SC4 results on these 160 concepts were known before the graded and positional rules were frozen, so only the intermediate strengths, amplifications, non-answer spans, and joint lesions constituted newly tested states (Section~2.5). As more output was removed, each lesion progressively worsened its own selective deficit (confirmatory test H2d, Holm \emph{p}~$<$~.001, Figure 3C, Supplementary Figure S2). Compared with retaining 75\% of output, complete ablation increased naming loss under WR8 by 0.76~[0.42,~1.13]~nats and six-option choice loss under SC4 by 1.42~[1.34,~1.50]~logits. Plotting six-option loss against naming loss across severity levels traced two diverging trajectories (Figure 3C). Across 25\%, 50\%, and 75\% retained output, SC4 six-option losses were 1.01~[0.91,~1.10], 0.50~[0.43,~0.57], and 0.22~[0.18,~0.26]~logits, while its naming-loss upper bounds stayed at or below 0.06 nats. Under WR8, by contrast, six-option losses remained negative ($-$0.74 to $-$0.33 logits) and naming losses were 0.40~[0.14,~0.69], 0.20~[0.02,~0.39], and 0.08~[$-$0.002,~0.17]~nats. Because that lightest 75\%-retained WR8 naming interval grazed zero at $-$0.002 nats, the strict twelve-condition conjunctive test requiring every partial lesion to stay above zero was not supported (H2f, Supplementary Table~S5). Even so, neither lesion shifted toward the other's deficit at any strength. The same task crossover appeared on the 120 held-out semantic families: WR8 impaired naming by 0.55~[0.26,~0.89]~nats against 0.14~[0.01,~0.30]~nats for SC4, whereas SC4 impaired definition choice by 0.93~[0.76,~1.09]~logits and WR8 raised definition-choice margins by 1.10~[0.98,~1.23]~logits.

Combining WR8 and SC4 in a simultaneous joint lesion tested whether word retrieval and response selection combine additively or interact (confirmatory conjunctive test H2g, Holm \emph{p}~$<$~.001, Figure 3C). In free naming on the 160 battery concepts, the joint-lesion interaction was $-$0.03~[$-$0.07,~0.01]~nats, within our $\pm 0.20$-nat equivalence bounds, so the two single-lesion losses combined additively. In six-option choice, where competing options must be evaluated, the joint loss was 0.37~[0.32,~0.42]~logits above the sum of the single losses. Disabling SC4 reduced WR8's single-lesion choice gain, while total joint loss stayed smaller than the SC4 loss alone. On the 120 held-out families, joint naming loss was 0.69~[0.36,~1.08]~nats, matching the sum of the 0.55-nat WR8 and 0.14-nat SC4 losses, whereas joint definition-choice loss canceled to $-$0.09~[$-$0.30,~0.11]~logits. Overt generated naming accuracy on the 120 families showed smaller shifts in the same direction: .90~[.84,~.95] intact, .85~[.78,~.91] under WR8, .87~[.80,~.93] under SC4, and .83 under the joint lesion (.04~[.01,~.08] below SC4). Together, these results indicate that WR8 supplies first-token lexical evidence at the answer positions whereas SC4 resolves competition among presented options. We next asked how these two operations behave across the clinical cueing, error, and semantic-diversity markers of SD and SA.

\subsection{Cueing dynamics, semantic error profiles, and group-profile comparisons}

Having identified WR8 with answer-stage word retrieval and SC4 with competition resolution among options, we examined the remaining clinical naming and cueing markers of SD and SA (Table~1, Figure 4). Under the CSC framework, patients with SA show larger benefits from valid phonemic cues, high vulnerability to miscues, and more associative naming errors than patients with SD. In this account, impaired semantic control leaves intact concepts sensitive to external support or distraction, whereas degraded conceptual knowledge in SD leaves cues little stored information to activate \citep{jefferies2006semantic,jefferies2008deficits,soni2009l}. Testing WR8 and SC4 across these markers separated valid-cue reliance, which tracked word-retrieval loss, from answer-stage miscue asymmetry, which tracked SC4 loss, while identifying three SA markers that neither lesion reproduced.

\begin{figure}[tbp]
\centering
\includegraphics[width=\textwidth]{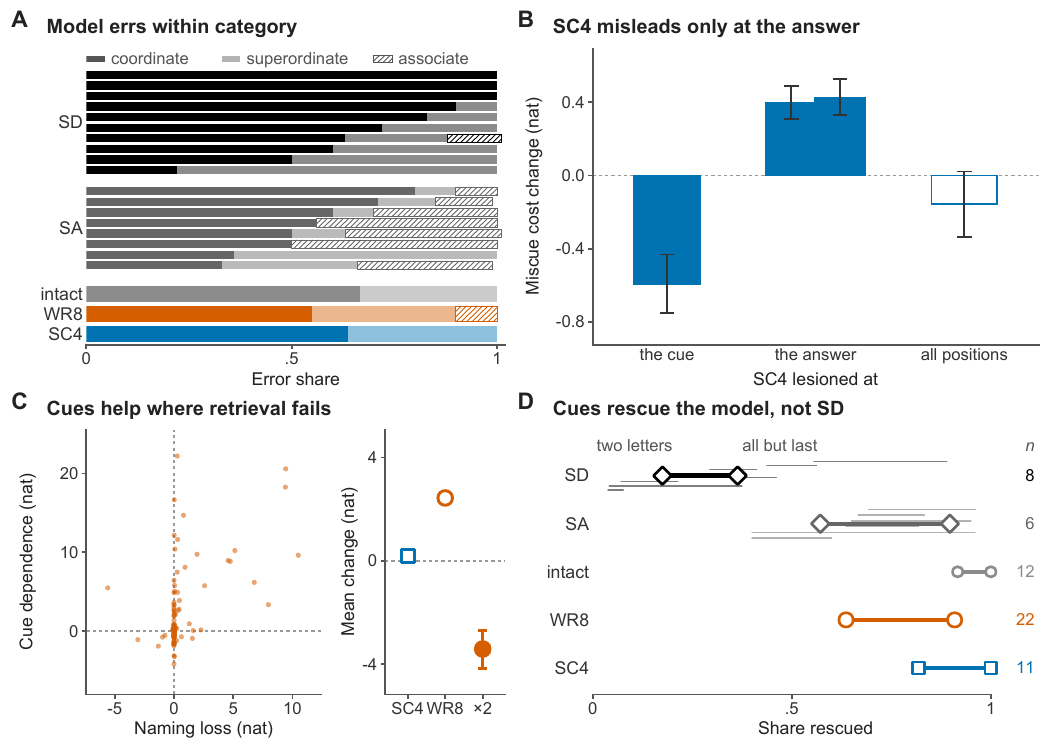}
\caption{\textbf{Clinical markers and the source of cue benefit.} (A) Error types of 10 SD and 8 SA patients \citep{jefferies2006semantic} and of the intact, WR8 and SC4 model (12, 20 and 11 errors). In each row's color, the dark segment marks coordinates, the light segment superordinates and the hatched segment associates. (B) Miscue cost change after SC4 lesions at the cue, at the answer in two runs (H4d, H4e) and at all positions. (C) WR8 naming loss against cue dependence change (H4b), with the mean changes after SC4 and WR8 (H4a) and after WR8 doubled ($\times$2, H4c). (D) Naming failures rescued by two phonemes or letters and by all but the last, 8 SD and 6 SA patients singly and pooled \citep{jefferies2008deficits} and the model. The number at the right (n) counts patients for SD and SA and naming failures for the model. Error bars are 95\% bootstrap intervals over 100 concepts. The SC4 and WR8 means in (C), sums of two estimates, carry no interval.}
\label{fig:markers}
\end{figure}

\begin{table}[tbp]
\caption{Clinical markers of SD and SA and the model's values after the WR8 and SC4 lesions.}
\label{tab:markers}
\vspace{6pt}   
\centering
\footnotesize
\setlength{\tabcolsep}{3pt}
\renewcommand{\arraystretch}{1.15}
\begin{tabular}{@{}>{\raggedright\arraybackslash}p{4.9cm}>{\raggedright\arraybackslash}p{1.25cm}>{\centering\arraybackslash}p{0.8cm}>{\centering\arraybackslash}p{0.8cm}>{\raggedright\arraybackslash}p{3.2cm}>{\raggedright\arraybackslash}p{3.2cm}>{\raggedright\arraybackslash}p{1.5cm}@{}}
\toprule
 & & \multicolumn{2}{c}{Patients} & \multicolumn{2}{c}{Model lesion} & \\
\cmidrule(lr){3-4} \cmidrule(lr){5-6}
Marker & Figure & SD & SA & WR8 & SC4 & Damage \\
\midrule
Frequency effect (nats) & 2B, 2D & $+$ & ($+$) & 1.14~[0.54,~1.78] & $-$0.14~[$-$0.30,~0.02] & retrieval \\\addlinespace[2.5pt]
Naming worse than comprehension & 3A & $+$ & $-$ &  &  & retrieval \\
\hangindent=1em\hangafter=1\hspace{1em}naming loss (nats) &  &  &  & 0.84~[0.45,~1.26] & 0.03~[$-$0.02,~0.08]\textsuperscript{a} &  \\
\hangindent=1em\hangafter=1\hspace{1em}definition-choice margin (logits) &  &  &  & $+$1.10~[0.98,~1.23] & $-$0.93~[$-$1.09,~$-$0.76] &  \\\addlinespace[2.5pt]
Control effect (logits) & 2B, 2C & $-$ & $+$ & $-$0.09~[$-$0.37,~0.20] & 4.05~[2.41,~5.66] & control \\\addlinespace[2.5pt]
Semantic errors (proportion) & 4A &  &  &  &  & intact pattern\textsuperscript{b} \\
\hangindent=1em\hangafter=1\hspace{1em}coordinate &  & .74 & .54 & .55 & .64 &  \\
\hangindent=1em\hangafter=1\hspace{1em}superordinate &  & .25 & .18 & .35 & .36 &  \\
\hangindent=1em\hangafter=1\hspace{1em}associate &  & .01 & .27 & .10 & .00 &  \\\addlinespace[2.5pt]
Miscue cost (nats) & 4B & n.t. & $+$ & 0.50~[$-$0.01,~1.05]\textsuperscript{c} & 0.40~[0.31,~0.49]\textsuperscript{d} & control \\\addlinespace[2.5pt]
Rescue by a two-letter cue & 4D, 5C & .18 & .57 & .64~[.43,~.83] & .82~[.56,~1.00] & none\textsuperscript{e} \\\addlinespace[2.5pt]
Diversity slope, SC4 $-$ WR8 (nats) & none & $-$ & $+$ & \multicolumn{2}{>{\raggedright\arraybackslash}p{\dimexpr 6.4cm+6pt\relax}}{$-$0.17~[$-$0.55,~0.19]\textsuperscript{f}} & none \\\addlinespace[2.5pt]
Item consistency (partial $r$) & 5A, 5B & $+$ & $-$ & $-$.09~[$-$.20,~.03] & .04~[$-$.09,~.24] & none\textsuperscript{g} \\
\bottomrule
\end{tabular}
\par\vspace{4pt}
\begin{minipage}{\textwidth}\scriptsize
\textit{Note.} SD, semantic dementia. SA, semantic aphasia. WR8, the eight word retrieval components (seven experts and one attention head). SC4, the four semantic control components (attention heads). Patient columns summarize the published group findings: $+$ present or strong, ($+$) weak, $-$ absent, n.t.\ not tested in these sources. Error proportions are from our reanalysis of Jefferies and Lambon Ralph (2006, Tables 4 and 5) and rescue by the two-phoneme cue from Jefferies et al. (2008, their Figure 2). The frequency effect and the diversity slope are from Hoffman et al. (2011), naming worse than comprehension from Lambon Ralph et al. (2001) and Jefferies and Lambon Ralph (2006), the control effect and item consistency from Jefferies and Lambon Ralph (2006), and the miscue cost of SA from Soni et al. (2009). Model columns give losses or changes after complete ablation with 95\% bootstrap intervals in brackets, except the error and rescue proportions, which come from generated answers on the naming battery (20 WR8 and 11 SC4 errors) with the two-letter cue. Damage names the kind of damage the marker points to in the model (impaired retrieval, impaired control, the model's default, or none of the lesions tested). Figure lists the panels that show the marker.\par
\textsuperscript{a} On the naming battery. On the final families SC4 lowered naming by 0.14 [0.01, 0.30] nats and WR8 by 0.55 [0.26, 0.89]. The word-to-definition matching loss after WR8 was $-$0.01 [$-$0.10, 0.09] logits.\par
\textsuperscript{b} Errors within the category are the model's default (intact .67 / .33 / .00), and no lesion reproduced the associates of SA.\par
\textsuperscript{c} Descriptive estimate with a descriptive bootstrap interval, as in Figure 4B.\par
\textsuperscript{d} Lesion at the answer positions. The lesion applied while the cue is read gave $-$0.59 [$-$0.75, $-$0.43] nats. Because the WR8 lesion also raised the miscue cost, the miscue cost points to control only together with the cue benefit, which rose 0.44 [0.29, 0.60] nats less (H4d). None of 100 matched random sets of four heads at the same positions reached this asymmetry (largest 0.21, exploratory).\par
\textsuperscript{e} Both lesions rescued more than either patient group, and all-but-last-letter cues rescued .89 to 1.00 of the failures in every state, and no lesion reproduced the limited rescue of SD.\par
\textsuperscript{f} Difference between the two lesions' slopes of naming loss on semantic diversity, in nats per standard deviation, opposite in sign to the patients, with an interval that includes zero.\par
\textsuperscript{g} Among lesions that impaired naming, only the learned lesion optimized toward a damaged semantic hub produced positive consistency, weakly, at .24 [.07, .40], while one comprehension-selective layer-28 query mask gave .28 [.10, .46] without altering naming (Section 3.4).
\end{minipage}
\end{table}

Total cue dependence ($R = b + m$) combines the benefit of a valid two-letter cue such as ``go'' for goldfish with the cost of an associative miscue such as ``bo'' for bowl. We first tested our prespecified prediction that cue dependence would rise more after the SC4 control lesion than after the WR8 retrieval lesion. The data reversed that prediction (confirmatory test H4a, Holm \emph{p}~=~1.000): across the 100 cueing concepts, cue dependence rose substantially more under WR8 than under SC4, with an SC4-minus-WR8 difference of $-$2.24~[$-$3.28,~$-$1.33]~nats (Figure 4C). Two mechanism tests explained why cue dependence tracked WR8. Across the 100 concepts, the more severely the WR8 lesion impaired uncued naming of a concept, the more that concept's cue dependence increased, with a rank correlation (Spearman \emph{r} resampled across concepts) of .54~[.37,~.68] (confirmatory test H4b, Holm \emph{p}~$<$~.001, Figure 4C). Conversely, amplifying WR8 output twofold ($\alpha = 2$ in Equation 2) drove cue dependence down by 3.41~[2.70,~4.15]~nats (confirmatory test H4c, Holm \emph{p}~$<$~.001, Figure 4C). Because WR8 supplies first-token evidence for the target word while SC4 barely alters unhinted free naming (Section~3.2), giving the target's opening letters directly compensates for lost WR8 retrieval signal.

Progressive letter-by-letter cueing across 132 concepts showed high cue rescue across intact, WR8, and SC4 states alike, missing both the poor rescue of SD and the lesion-induced rescue gain of SA (Figure 4D, Table~1). In our reanalysis of \citet{jefferies2008deficits}, two-phoneme cues rescued .18 of unnamed pictures in SD versus .57 in SA, and all-but-last-phoneme cues rescued .36 in SD versus .90 in SA. In the model, two-letter cues rescued .64~[.43,~.83] of 22 naming failures under WR8, .82~[.56,~1.00] of 11 failures under SC4, and .92~[.73,~1.00] of 12 failures in the intact model. All-but-last-letter cues rescued .91~[.76,~1.00] under WR8 and all failures under SC4 and the intact model. With only 11 and 12 failures under SC4 and the intact state, their rescue rates had wide overlapping intervals, and SC4's .82 stayed numerically below the intact .92 baseline. SC4 therefore did not reproduce the elevated cue benefit of SA, and neither lesion approached the low rescue rate of SD.

In full-sequence SC4 ablation, overall miscue cost stayed near zero ($-$0.16~[$-$0.34,~0.02]~nats), while valid-cue benefit rose by 0.35~[0.21,~0.49]~nats (descriptive, Figure 4B). Position-restricted ablations using the constant hinted-demonstration baseline (Section~2.3.5) uncovered opposing effects across prompt spans (Figure 4B). We ablated SC4 only at the answer positions, after the model had read the definition and the misleading hint (``bo'') intact. Under this lesion, miscue cost rose by 0.40~[0.31,~0.49]~nats while valid-cue benefit was virtually unchanged at $-$0.04~[$-$0.14,~0.05]~nats, giving an asymmetry of 0.44~[0.29,~0.60]~nats (confirmatory conjunctive test H4d, Holm \emph{p}~$<$~.001, Figure 4B). The graded and positional run contrasted prompt spans, and its answer-position arm repeated the H4d condition on the same 100 concepts (Section~2.5). In this run, ablating SC4 over the middle span where the model reads the cue line cut miscue cost by 0.59~[0.43,~0.75]~nats, whereas ablating SC4 at the answer positions raised miscue cost by 0.43~[0.33,~0.53]~nats (confirmatory test H4e, Holm \emph{p}~$<$~.001, Figure 4B). In a follow-up check, none of 100 matched random sets of four attention heads lesioned at the answer positions produced as large a miscue cost (maximum 0.28 nats) or as large an asymmetry (maximum 0.21 nats, exploratory). These results suggest that SC4 heads transmit cue information forward while reading the prompt and resist misleading associates when selecting the answer. Full WR8 ablation also descriptively raised raw miscue cost by 0.50~[$-$0.01,~1.05]~nats alongside its large cue-benefit rise (Table~1). Raw miscue cost alone is therefore non-specific, and only the answer-position asymmetry between miscue cost and cue benefit distinguishes SC4 from WR8.

Next, we evaluated semantic naming error categories across 156 held-out concepts (Figure 4A, Table~1) against our reanalysis of individual patient data from \citet{jefferies2006semantic}. Among single-word semantic errors in patients, SD errors ($n = 10$) were almost exclusively within-category (.74~[.58,~.88] coordinates such as cat for dog, .25~[.11,~.41] superordinates such as animal, and .01~[.00,~.04] associates). SA errors ($n = 8$), by contrast, included a substantial associative share (.54~[.44,~.65] coordinates, .18~[.06,~.33] superordinates, and .27~[.16,~.39] associates), and the SA-over-SD associative difference was .26~[.14,~.38]. Over the model's five candidate words (such as goldfish, shark, animal, bowl, and blouse), the shift toward associative minus coordinate and superordinate probability was .06~[.03,~.09] higher under SC4 than under WR8. This difference lay .04~[.01,~.08] above the general-weakening prediction of Equation (3) (confirmatory test H3a, Holm \emph{p}~=~.012). The test was therefore supported under the frozen positive-excess rule, although the excess fell below our .05 threshold for a substantive shift. That small difference came entirely from WR8 lowering associative candidate probability, whereas SC4 left associative probability unchanged at .00~[$-$.01,~.01]. Overt generated semantic errors stayed almost entirely within the target category. Associates accounted for 0 of 12 semantic errors in the intact model, .10 of 20 after WR8, and 0 of 11 after SC4, so only the WR8 lesion produced any (Figure 4A, Table~1). Expanding retrieval ablation to WR30 produced no excess shift away from associates over general weakening ($-$.01~[$-$.07,~.03], confirmatory test H3b, Holm \emph{p}~=~.270, not supported). An adapted production task using words with two distinct meanings (homographs) from \citet{noonan2010elucidating} showed ceiling accuracy without associative errors (Supplementary Material S2.5 and S3.8). Similarly, testing sensitivity to semantic diversity across the 120 held-out families (with both spellings scored in naming, Supplementary Material S3.12) showed no reliable slope difference between SC4 and WR8 in naming ($-$0.17~[$-$0.55,~0.19]~nats per standard deviation of diversity, Table~1), definition choice (0.08~[$-$0.10,~0.29]~logits), or synonym choice ($-$0.10~[$-$0.27,~0.07]~logits).

Finally, we fitted the published SD and SA group profiles with two accounts. In a single-lesion severity account, the two groups differ only in the strength of one lesion, and in a two-lesion account, the WR8 and SC4 lesions vary independently. Both accounts predicted the held-out markers about equally well, so the group profiles cannot decide between a difference in kind and one in degree (Supplementary Material S3.11). Across all tests so far, neither WR8 nor SC4 reproduced the two hallmarks that CSC attributes to lost conceptual knowledge in SD: failing the exact same concepts across production and comprehension, and gaining minimal rescue from cues. Our final experiments asked whether broader middle-layer damage in the model produces that profile.

\subsection{Searching for the profile of lost conceptual knowledge}

Under the CSC framework, if a lesion destroys stored conceptual representations rather than impairing word-form retrieval or response selection, the same concepts should fail in naming and in comprehension (positive cross-task item consistency). Initial-letter cues should also rescue few failed names, because the concept is unavailable to guide completion \citep{jefferies2006semantic,jefferies2008deficits}. Across the 120 held-out semantic families, where every concept was tested on both naming from definition and fine-grained definition choice, neither WR8 nor SC4 produced item consistency (Figure 5A, B, Table~1). Controlling for word frequency, token count, semantic diversity, and intact scores, the partial correlation between naming loss and definition-choice loss was $-$.09~[$-$.20,~.03] under WR8 (which spared comprehension) and .04~[$-$.09,~.24] under SC4 (which impaired definition choice while barely affecting naming).

\begin{figure}[tbp]
\centering
\includegraphics[width=\textwidth]{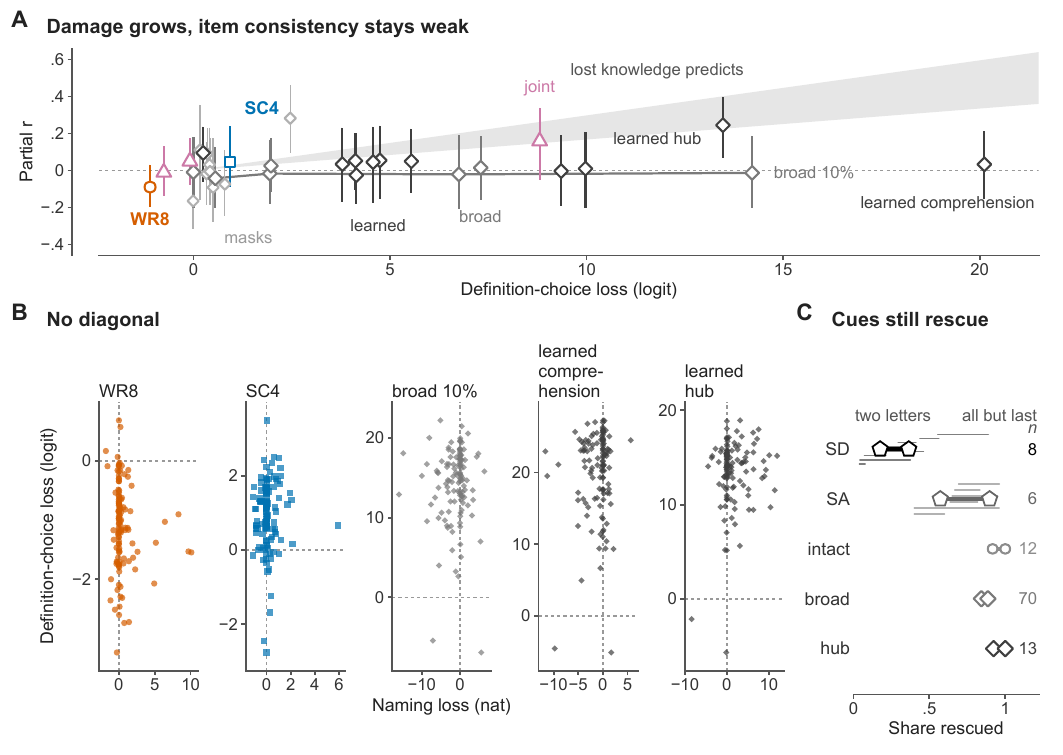}
\caption{\textbf{Lost knowledge, a profile that only the learned hub lesion approaches, and weakly.} Lost knowledge predicts that the same families fail in both tasks and cues rescue little. (A) Partial correlation of naming and definition-choice loss against definition-choice loss for 32 lesion states, broad lesion strengths joined, the prediction shaded. (B) Naming against definition-choice loss per family under WR8, SC4, the broad lesion at 10\% kept and the learned comprehension and hub lesions. (C) Naming failures rescued by two phonemes or letters and by all but the last, as in Figure~4D, for the patients, the intact model, the broad and the learned hub lesion, with n as in Figure~4D. Naming is scored in both spellings of each name (Supplementary Material S3.12). Partial correlations control frequency, token count, intact scores and semantic diversity. Error bars in (A) are 95\% bootstrap intervals over 120 families. Axes in (B) are scaled per facet because the losses differ by an order of magnitude between lesions (Section~3.4).}
\label{fig:lostknowledge}
\end{figure}

To test whether broader or optimization-targeted damage in the model's middle layers (layers 16 to 31) induces this profile, we evaluated the learned, broad, and weight-masking lesions of Section~2.4 on the same 120 held-out families (exploratory without matched random gate or mask baselines, Figure 5A to 5C). Inflicting severe comprehension damage alone did not make the same concepts fail across tasks. The learned comprehension lesion was fitted on the 121 non-test families to impair definition choice while sparing naming. It lowered held-out definition-choice margins by 20.12~[19.04,~21.13]~logits while improving naming by 1.17~[0.72,~1.64]~nats, with a cross-task partial correlation of .03~[$-$.16,~.21] (Figure 5A, B). Likewise, the broad middle-layer lesion that retained only 10\% of expert output across all 2,048 experts in layers 16 to 31 lowered definition-choice margins by 14.21~[13.35,~15.02]~logits. It also cut uncued generated naming on the 132-concept battery to .47~[.39,~.55]. Yet its cross-task partial correlation stayed at $-$.01~[$-$.20,~.19], and two-letter and all-but-last-letter cues still rescued .84~[.75,~.92] and .89~[.81,~.96] of its 70 missed names (Figure 5A to 5C).

The learned semantic-hub lesion was a soft-gate state fitted on the 121 non-test families toward shared rare-word losses in naming and comprehension. Among lesions that impaired naming, only this lesion impaired both tasks simultaneously on the 120 held-out families (Figure 5A, B). It lowered target naming by 1.56~[0.99,~2.15]~nats and definition-choice margins by 13.47~[12.81,~14.06]~logits, and produced a weak positive partial correlation of .24~[.07,~.40] between naming loss and comprehension loss across concepts. Even under this hub-targeted lesion, however, overt uncued naming accuracy on the 132 battery concepts (whose prompts open with three worked demonstrations) remained at .90~[.85,~.95] compared with .91~[.86,~.95] intact, and two-letter cues still rescued .92~[.75,~1.00] of its 13 missed names (Figure 5C). Across all 32 lesion states analyzed on the semantic families, only one other state had an unadjusted 95\% confidence interval for item consistency above zero (partial \emph{r} = .28~[.10,~.46]). This state was a weight-masking lesion that zeroed one attention input matrix (the query matrix) of layer 28 and left naming unchanged (Figure 5A, Supplementary Figure S1). Among the lesion states tested on progressive cueing, none reduced two-letter cue rescue toward the .18 rate observed in patients with SD.

Table~1 summarizes all eight clinical markers across published patient cohorts and our model lesions. Across the four result sections, targeted lesions directly realized two computational deficits while leaving the full lost-knowledge profile unproduced. Disabling late-layer retrieval components (WR8) reproduced the rare-word naming penalty and naming-worse-than-comprehension gap of SD alongside elevated valid-cue reliance, while leaving word-to-definition comprehension within its noninferiority bound. Disabling middle-layer control heads (SC4) reproduced the distractor-driven choice deficit and answer-stage miscue asymmetry of SA, while missing SA's unhinted naming deficit, larger cue benefit, associative errors, and semantic-diversity effect. Cross-task item consistency paired with poor cue rescue never arose under retrieval or control lesions and was only weakly approximated on item consistency alone by the hub-optimized lesion. That pair therefore remains the CSC candidate signature for lost conceptual knowledge.

\section{Discussion}

We asked whether internal lesions in a pretrained language model without built-in functional modules can account for the clinical dissociation between SD and SA, what the localized components compute, and which deficits drive or fail to drive each clinical marker. In Qwen3-30B-A3B-Instruct-2507, localizing components solely by the two defining clinical contrasts isolated disjoint sets whose lesions doubly dissociated rare-word naming from high-demand distractor rejection on held-out items (Figure 2). An exploratory search in Phi-3.5-MoE, which failed the inclusion criterion, reproduced the retrieval profile across tasks after excluding two experts whose removal broke ordinary text processing, but not the choice-control profile. Position-restricted and graded interventions indicated that the seven late-layer experts and one attention head in WR8 supply lexical evidence for the target's first token at the answer positions while sparing word-to-definition matching. The same interventions indicated that the four middle-layer attention heads in SC4 instead resolve competition among presented options and resist misleading cues at the answer stage (Figures 3 and 4). At the same time, the error-profile contrast fell below our substantive-effect threshold, and cue dependence rose more under WR8 than under SC4. Neither lesion reproduced SA's associative errors or diversity slope, and no tested lesion jointly produced the cross-task item consistency and poor cue rescue of SD (Table~1, Figure 5).

\subsection{Separating impaired word retrieval from degraded conceptual representations}

Because WR8 was localized using rare-versus-common naming from definitions, equating any SD-like naming frequency effect with conceptual loss would misclassify WR8 as a conceptual store. Across our held-out tests, disabling WR8 impaired naming from definition while leaving word-to-definition matching within its noninferiority bound and increasing reliance on two-letter cues. Within this model, a naming-only frequency localizer therefore isolated post-conceptual word retrieval rather than a shared conceptual hub, matching the lexical retrieval deficit documented in post-stroke anomia and the meaning-to-word output pathway of hub-and-spoke and psycholinguistic production models \citep{dell1997lexical,foygel2000models,lambonralph2001no,howard2006distinguishing,kittredge2008where,mirman2015neural}. Within aphasia research, access impairments break down at distinct processing steps: \citet{thompson2015varieties} distinguished failing to resolve competition between responses, in SA, from failing to activate concepts from sensory input, in Wernicke's aphasia. WR8 adds a post-conceptual output locus in the model, implemented by late-layer experts and an attention head in layers 37 to 46 that promote the first token of the target word at the answer positions. Mechanistic interpretability studies trace how the components of intact transformers compute. They report that feedforward layers, the kind of subnetwork each expert is, store factual associations \citep{meng2022locating} and promote candidate tokens in the output vocabulary \citep{geva2021transformer,geva2022transformer}, in line with this output role of the WR8 experts.

The strongest competing interpretation of WR8 is that ablating it inflicted mild degradation on conceptual representations. As shown in the connectionist model of \citet{lambonralph2001no}, mild conceptual damage can penalize rare words and impair naming more than comprehension because naming requires generating an exact word form whereas comprehension requires only choosing between alternatives. Furthermore, because WR8 unexpectedly raised choice margins across six-option choice, definition choice, and non-semantic string matching, a generic multiple-choice margin boost could in principle mask a subtle comprehension loss on choice readouts alone. Three converging observations nevertheless favor post-conceptual retrieval over degraded concepts. First, word-to-definition matching on the identical 160 concepts showed an estimate of $-$0.01~[$-$0.10,~0.09]~logits, well inside both the 0.73-logit noninferiority margin and 0.20 logits. Across the 120 semantic families, naming losses also did not correlate with definition-choice losses (\emph{r} = $-$.09). Second, at the final prompt position, WR8's removed activation added 2.28 logits more to the first token of the target name than, on average, to the first tokens of the other concepts' names. Third, restricting WR8 ablation to the answer positions, after the definition had been read intact, already produced most of the naming loss (0.70 of 0.84 nats). Retaining 75\% of WR8's output locally at those answer positions recovered 0.62 nats of naming and cut initial-letter cue benefit by 1.45 nats. Why WR8 elevates multiple-choice label margins remains an open circuit question. Possibly, the lesion reduces competition from open-vocabulary lexical tokens when single option letters are scored.

On the control side, localizing by distractor interference isolated four middle-layer attention heads in layers 9 to 27 (SC4) whose ablation loss scaled with probe-to-distractor semantic similarity and cost non-semantic string matching a fifth as much. Position-restricted ablations indicated that disabling SC4 while reading the cue reduced miscue cost, whereas disabling SC4 at the answer positions raised miscue cost without raising valid-cue benefit. In intact transformers, middle- and late-layer attention heads select among retrieved candidate answers \citep{yu2024mechanistic} and resolve conflicts between stored facts and the prompt \citep{ortu2024competition}. \citet{mcdougall2024copy} identified copy-suppression heads that lower the probability of words appearing earlier in the context. Copy suppression could contribute to resisting prompt-borne miscues at the answer position, although copy suppression alone would not explain why SC4 loss scaled with probe-to-distractor semantic similarity on unhinted feature-matching trials. Viewing SC4 through the two-component control architecture of \citet{hoffman2018concepts}, which separates controlled semantic retrieval from post-retrieval response selection, also clarifies which SA markers SC4 missed. In \citet{hoffman2018concepts}, damaging response selection alone yielded little sensitivity to meaning dominance or cueing, matching SC4's null results on semantic diversity, homographs, associative errors, and valid-cue benefit. Moreover, patients with SA name poorly without cues, whereas ablating SC4 barely altered unhinted naming. This contrast marks a clear limit of SC4 as a full model of SA. Exploratory searches also identified partially overlapping and disjoint sets (SC4b and SC32) with held-out control effects, suggesting that control operations span multiple component groups in the network.

\subsection{Diagnostic implications for semantic disorders and testable predictions}

If patients work as the model does, these interventions clarify what individual behavioral markers can and cannot establish on their own. In the model, post-conceptual retrieval damage (WR8) produced a naming frequency effect in target log-probability and strong cue dependence while word-to-definition comprehension stayed intact. Per-token and first-token rank metrics supported the frequency effect, alongside subword-length effects. Aphasic patients with lexical retrieval deficits and relatively intact concepts likewise show a naming frequency effect \citep{kittredge2008where} and benefit from phonemic cues \citep{howard2006distinguishing,meteyard2018does}. Neither a naming-only frequency effect nor cue responsiveness alone therefore demonstrates that conceptual representations are degraded or preserved. For those two markers in isolation, our results align with \citet{chapman2020evaluating} that single behavioral contrasts do not automatically separate damaged representations from damaged access. Under the CSC framework, genuine conceptual degradation instead produces frequency sensitivity in comprehension as well as naming, cross-task item consistency, and poor rescue by phonemic cues because degraded concepts leave cues little to activate \citep{jefferies2006semantic,jefferies2008deficits}. In our model, neither retrieval nor control lesions produced cross-task item consistency or poor cue rescue. No tested lesion generated both hallmarks together. The learned hub lesion yielded only weak consistency at \emph{r} = .24 while cues still rescued .92 of its errors. Our learned searches also covered only middle layers 16 to 31 without random-gate baselines. This study therefore does not positively instantiate conceptual loss. Instead, it isolates cross-task consistency paired with poor cue rescue, alongside comprehension frequency sensitivity, as the CSC storage profile that pure retrieval and selection lesions fail to mimic.

Our findings also generate two falsifiable predictions for neuropsychological studies. First, concept-by-concept cue dependence increased with concept-by-concept naming loss under WR8. In patients whose anomia reflects post-conceptual lexical retrieval failure with intact comprehension, phonemic cues should therefore help more on the specific items that are harder to retrieve unhinted. Second, we translate token position in the prompt into presentation timing within a naming trial, an analogy that only human experiments can test directly. Under this analogy, we hypothesize that an associative miscue disrupts patients with SA most when delivered immediately before spoken response initiation rather than earlier during stimulus encoding.

\subsection{Emergent division of labor versus pre-structured architectures}

Earlier computational models of SD and SA damaged a hub or a control circuit, or applied a damage rule or a severity parameter, each fixed in advance by their designers \citep{rogers2004structure,gotts2002impact,hoffman2018concepts,jackson2021reverseengineering,roelofs2023accounting}. Our findings complement that tradition in two respects: disjoint retrieval and response-selection sets were localized post hoc in a pretrained transformer without designer-assigned semantic modules, and applying a naming-frequency localizer isolated post-conceptual word retrieval rather than a shared conceptual hub. Comparison with single-parameter severity fits is likewise informative. \citet{roelofs2023accounting} accounted for naming, comprehension, and repetition in 49 patients with SD, Alzheimer's disease, and mild cognitive impairment by varying one severity parameter in WEAVER++. Consistent with that result, fitting published SD and SA group summaries across three marker groups yielded indistinguishable out-of-sample error for a single-lesion severity trajectory and a two-lesion model (Section~3.3). Group-mean curve fitting alone was underconstrained, whereas grading WR8 and SC4 across naming and six-option choice traced diverging deficit trajectories (Figure 3C). Each lesion's own deficit grew with lesion strength (H2d), although the strict twelve-condition test missed at the lightest WR8 retention level (H2f).

For language-model interpretability, pairing clinical localizers with cross-format, position-restricted, and graded ablations extends recent LLM lesion studies \citep{li2024toobig,wang2025emergent,wang2025bridging,roll2026artificial,wang2026componentlevel,yang2026lesioned,fridriksson2026stroke} from matching syndrome scores to identifying component operations. The contrastive clinical localizers isolated late-layer routed experts that promote rare target word forms at the answer position and middle-layer attention heads that adjudicate among competing options.

\subsection{Limitations and future directions}

Several methodological boundaries define the scope of these results and point to direct extensions. First, confirmatory tests come from one model that met our inclusion criterion (Qwen3-30B-A3B-Instruct-2507), alongside exploratory checks in Phi-3.5-MoE. That model failed high-demand baseline accuracy, so its control contrast is uninterpretable under our criterion, and its retrieval check required excluding two experts whose removal broke ordinary text processing. These results show that a retrieval-versus-selection division can emerge in a pretrained MoE model, and our released inclusion check, localizers, and batteries allow testing future models that meet the criterion. Second, text prompts replaced pictures and spoken phonemes with written definitions and two-letter prefixes, which may make prefix cue rescue easier than clinical phonemic cueing. Extending these word-level batteries to vision-language and audio-enabled models can test whether mapping visual inputs onto words exposes a stronger shared conceptual hub and whether spoken phonemic cues rescue naming as readily as letter prefixes. Third, rare English nouns span more subword tokens than common nouns. Adjusting for token count narrowed the summed naming contrast so its interval included zero, although per-token loss and first-token vocabulary rank still showed rare-word penalties. Fourth, complete ablation of WR8 and SC4 shifted continuous candidate log-probabilities substantially but lowered overt greedy naming accuracy far less than SD and SA lower patient naming. Accuracy fell from .90 to .85 on the final families, and the 240 naming concepts showed no reliable overt frequency interaction (Supplementary Table~S7). Overt generated error samples were correspondingly small, at 20 errors under WR8 and 11 under SC4. We compared them against error rates from published patient series, 10 patients with SD and 8 with SA in \citet{jefferies2006semantic} and 8 with SD and 6 with SA in \citet{jefferies2008deficits}. Testing larger multi-set lesions or larger batteries is needed to examine overt error profiles at clinical severity. Fifth, our learned hub searches covered only layers 16 to 31 on English items without matched random gate sets. Conceptual representations could therefore still be distributed across other layers, or finding them could require full-depth searches, multilingual stimuli, human neuroimaging alignment, and simulated rehabilitation tests \citep{wang2025bridging}.

\subsection{Conclusion}

Patients with SD and SA fail the same semantic tasks for distinct reasons. Targeted lesions in a pretrained language model with no built-in division of labor dissociated two underlying operations and clarified which clinical markers they produce. Disabling seven late-layer experts and one attention head selectively impaired retrieving rare target words at the answer positions, while word-to-definition comprehension stayed within its noninferiority bound. Disabling four middle-layer attention heads instead impaired rejecting strong semantic distractors and resisting answer-stage miscues. Neither division was built into the architecture. Because a naming frequency effect and valid-cue reliance arose without loss of word comprehension, neither marker alone demonstrates degraded conceptual storage in the model. Across 32 targeted, broad, weight-masked, and middle-layer learned lesions, cross-task item consistency paired with poor recovery from cues never arose from retrieval or control damage and was only weakly approximated on consistency alone by a hub-optimized lesion. If patients work as the model does, strong cross-task consistency together with poor cue rescue remains the candidate behavioral signature of lost conceptual knowledge.

\section*{Data Availability Statement}
The code, custom item sets, transcribed patient summary tables, frozen analysis plans, and results ledger for this study are available in the GitHub repository \url{https://github.com/amenertop/lesioned-lm-retrieval-control}, alongside scripts that reconstruct external normed datasets supplied by reference under their respective source licenses (Section~2.3 and Supplementary Material S2.6). The model weights are the public release of Qwen3-30B-A3B-Instruct-2507.

\section*{Ethics Statement}
The study used only patient data reported in published articles and collected no new data from people.

\section*{Author Contributions}
\textbf{He Wang:} Conceptualization, Methodology, Software, Investigation, Formal analysis, Data curation, Visualization, Writing (original draft), Writing (review and editing). \textbf{Jingbo Chen:} Validation, Writing (review and editing). \textbf{Wei Yuan:} Funding acquisition, Supervision, Writing (review and editing).

\section*{Funding}
The authors declare that financial support was received for this work and its publication. This work was supported by the National Social Science Fund of China, general project ``Generative artificial intelligence empowered construction and application of a multimodal disciplinary knowledge graph for linguistics'' (grant number 24BYY079).

\section*{Conflict of Interest}
The authors declare that the research was conducted in the absence of any commercial or financial relationships that could be construed as a potential conflict of interest.

\section*{Generative AI Statement}
The authors declare that generative AI was used in the creation of this manuscript. GLM (Zhipu AI) assisted with the experiments, and DeepSeek was used for language editing. The authors checked all output and take full responsibility for the content.

\section*{Supplementary Material}
The Supplementary Material for this article is provided as a separate file.

\bibliographystyle{Frontiers-Harvard}
\bibliography{references_bibtex}
\end{document}